\documentclass[10pt,twocolumn,letterpaper]{article}

\usepackage{booktabs,multirow,amssymb,graphicx}
\usepackage[pagenumbers]{cvpr}

\usepackage[T1]{fontenc}

\definecolor{cvprblue}{rgb}{0.21,0.49,0.74}
\usepackage[pagebackref,breaklinks,colorlinks,allcolors=cvprblue]{hyperref}

\def\confName{CVPR}
\def\confYear{2027}

\title{OWA-LAD: Open-World Agentic Component Modeling for Training-Free Logical Anomaly Detection}

\author{
Chao Huang$^{1}$ \quad
Jinyi Xu$^{1}$ \quad
Peng Chen$^{1}$ \quad
Maodong Wu$^{1}$ \\[3pt]
Yunkang Cao$^{2}$ \quad
Li Shen$^{1}$ \quad
Wenqi Ren$^{1}$ \quad
Xiaochun Cao$^{1}$ \\[5pt]
$^{1}$Sun Yat-sen University \quad
$^{2}$Hunan University
}

\begin{document}

\maketitle

\begin{abstract}
Industrial anomaly detection requires identifying both structural defects and violations of product composition. Existing component-aware methods often rely on predefined vocabularies, mask annotations, or product-specific rules, hindering adaptation to new products. We propose OWA-LAD, an agentic open-world framework for training-free logical and structural anomaly detection. Given normal images of a new product, OWA-LAD autonomously discovers semantically meaningful fine-grained components and constructs pixel-level masks. Closed-loop self-refinement combines semantic verification with generative visual grounding to obtain reliable seeds, while video-based cross-image mask propagation builds reusable frozen reference queues. Component-aware anomaly modeling then combines appearance, quantity, and spatial occupancy, without training neural networks on target data or invoking MLLMs at test time. On MVTec LOCO AD, OWA-LAD outperforms state-of-the-art training-free methods in logical anomaly detection. Results on MVTec AD and VisA further show that this capability is achieved while retaining competitive performance on conventional structural anomalies. On the logical anomaly benchmark VID-AD, it achieves 90.52\% mean image-level AUROC and ranks first under all five capture conditions. The code will be made publicly available.
\end{abstract}

\section{Introduction}
\label{sec:intro}

\begin{figure}[t]
    \centering
    \includegraphics[width=\columnwidth]{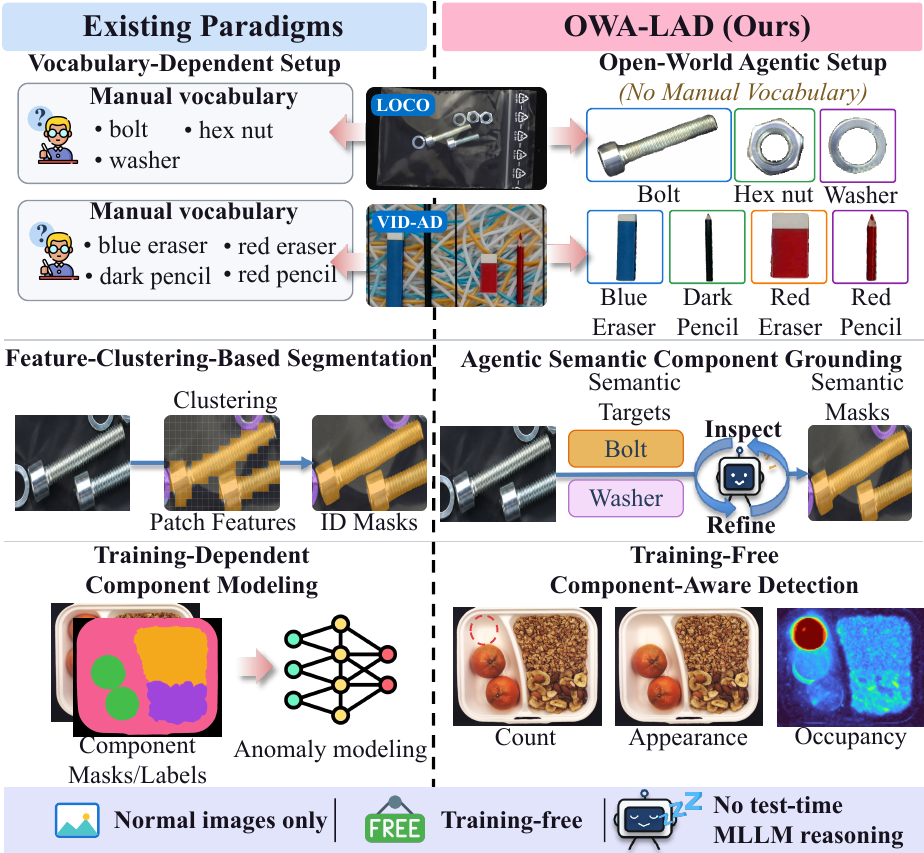}
    \caption{Comparison with representative existing paradigms.
    From top to bottom: manual vocabularies versus autonomous
    component discovery; feature clustering versus agentic
    semantic grounding; and training-dependent versus training-free
    component-aware detection. OWA-LAD uses only normal images
    and requires no test-time MLLM reasoning.}
    \label{fig:teaser}
\end{figure}

Industrial visual anomaly detection uses normal samples to identify structural defects and violations of product composition~\cite{bergmann2019mvtec,bergmann2022loco}. Structural anomalies include local scratches and damage, whereas logical anomalies involve missing components, incorrect quantities, or improper arrangements despite intact component appearances. These constraints call for joint appearance and composition modeling beyond local matching or reconstruction.

Existing component-aware methods often require manual mask annotations, predefined component vocabularies, or product-specific logical rules~\cite{kim2024psad,zhang2025logsad,zhang2026logico}, leaving adaptation to new products dependent on human knowledge of their composition. Feature clustering offers an automatic alternative~\cite{hsieh2024csad,fucka2025salad}, but the resulting categories may lack explicit semantic correspondence, and some approaches require task-specific network training. This raises a question: given normal images of a new product whose component categories are unknown, can we autonomously discover semantic components, construct their pixel-level masks, and detect anomalies? Figure~\ref{fig:teaser} contrasts existing paradigms with OWA-LAD at three levels: component definition, semantic grounding, and anomaly modeling.

Addressing this question requires connecting semantic understanding with reliable pixel-level grounding. Multimodal large language models (MLLMs) can describe components but struggle to produce precise masks. SAM3~\cite{carion2026sam3} supports mask retrieval from text and visual prompts, yet direct prompting may struggle to interpret complex component descriptions and ground their semantic constraints, such as target scope, exclusions, and part--whole relations. Generative image editing models offer strong semantic understanding and instruction following, but their outputs remain susceptible to target omissions, unintended edits, and spatial misalignment. These limitations motivate closed-loop visual feedback: agents verify semantics, inspect masks, and revise descriptions, editing instructions, and crops. Verified seeds and multi-reference propagation then support consistent component segmentation across images.

We propose OWA-LAD (Open-World Agentic Component Modeling for Training-Free Logical Anomaly Detection), which constructs semantic component representations from normal images (Fig.~\ref{fig:owa_framework}). The Discovery Agent first identifies component categories and their semantic scopes through cross-image observations. The Refinement and Judge Agents then combine semantic verification, generative grounding, visual feedback, and adaptive cropping in a closed loop to refine category definitions and obtain reliable component seeds. Using these seeds, we propagate component masks across independently captured normal images and organize the resulting image--mask pairs into frozen, category-specific pseudo-video reference queues. These queues support subsequent batch component segmentation through SAM3 visual queries and video tracking, without repeating agentic visual grounding for each query image. The resulting masks have explicit semantic descriptions, enabling component-aware anomaly detection to adapt to new products through automatic discovery and grounding.

Building on these representations, our training-free anomaly model jointly exploits appearance, quantity, and spatial occupancy. Image-level detection combines frozen visual features with component quantity deviations through discriminative subspace modeling of normality. Pixel-level localization integrates local appearance matching with category-specific occupancy discrepancies through appearance-gated fusion. Agents operate only during offline component construction; test-time inference uses frozen visual models and reference assets. This separation supports automatic product adaptation without target-data neural-network training or test-time MLLM reasoning.

Our main contributions are summarized as follows:

\begin{enumerate}
    \item We propose agentic open-world component modeling that discovers semantic components from normal images without manually specified vocabularies, mask annotations, or logical rules. Closed-loop self-refinement and video-to-image propagation construct pixel-level masks and reusable component references.

    \item We propose training-free component-aware anomaly modeling, combining appearance and quantity in discriminative subspaces, and integrating appearance matching with spatial occupancy discrepancies for logical and structural anomaly detection and localization.

    \item Experiments on MVTec LOCO AD, MVTec AD, VisA, and VID-AD demonstrate leading training-free performance on logical anomaly detection and competitive structural anomaly detection, with gains over training-based baselines on multiple localization metrics. OWA-LAD achieves 90.52\% mean image-level AUROC across VID-AD's 50 tasks, ranking first in all five conditions.
\end{enumerate}

\section{Related Work}
\label{sec:related}

\subsection{Industrial Anomaly Detection}

Industrial anomaly detection methods model normal features~\cite{defard2021padim,roth2022patchcore,gudovskiy2022cflow,yu2021fastflow}, reconstruct normal appearances~\cite{zavrtanik2022dsr}, distill knowledge~\cite{bergmann2020students,deng2022reverse,batzner2024efficientad}, or learn from synthetic defects~\cite{li2021cutpaste,zavrtanik2021draem,liu2023simplenet}. Recent approaches exploit pretrained visual and vision--language representations~\cite{jeong2023winclip,zhou2024anomalyclip,guo2025dinomaly}. While effective for structural defects, these approaches do not explicitly represent the component quantities and composition needed to detect logical anomalies.

\subsection{Logical Anomaly Detection and Component Modeling}

Global--local modeling~\cite{bergmann2022loco,yao2024glcf} and component representations~\cite{kim2024psad,hsieh2024csad,fucka2025salad} extend anomaly detection to product composition. Foundation-model approaches further exploit LLM-generated programs~\cite{zhang2024logicode} and multimodal reasoning~\cite{peng2026vllmlad}. LogSAD~\cite{zhang2025logsad} enables training-free detection through matching targets and compositional rules derived from supplied product-specific constraints. LogiCo~\cite{zhang2026logico} learns component-feature reconstruction and a segmentation-map discriminator for unified logical and structural detection. Reliance on component annotations, predefined vocabularies, product-specific logic, or target-data training motivates autonomous semantic component modeling for new products.

\subsection{Vision and Multimodal Foundation Models}

DINOv3~\cite{simeoni2025dinov3} provides dense visual features, Qwen3-VL-Embedding~\cite{li2026qwenembedding} supports cross-image semantic matching, and SAM3~\cite{carion2026sam3} combines prompt-based segmentation with video tracking. Their complementary capabilities do not alone establish a product's component vocabulary or its semantic mask boundaries. We coordinate these models through agentic feedback, generative grounding, and cross-image propagation to construct semantic component masks for training-free logical anomaly detection.

\section{Methodology}
\label{sec:method}

\begin{figure*}[t]
    \centering
    \includegraphics[width=\textwidth]
        {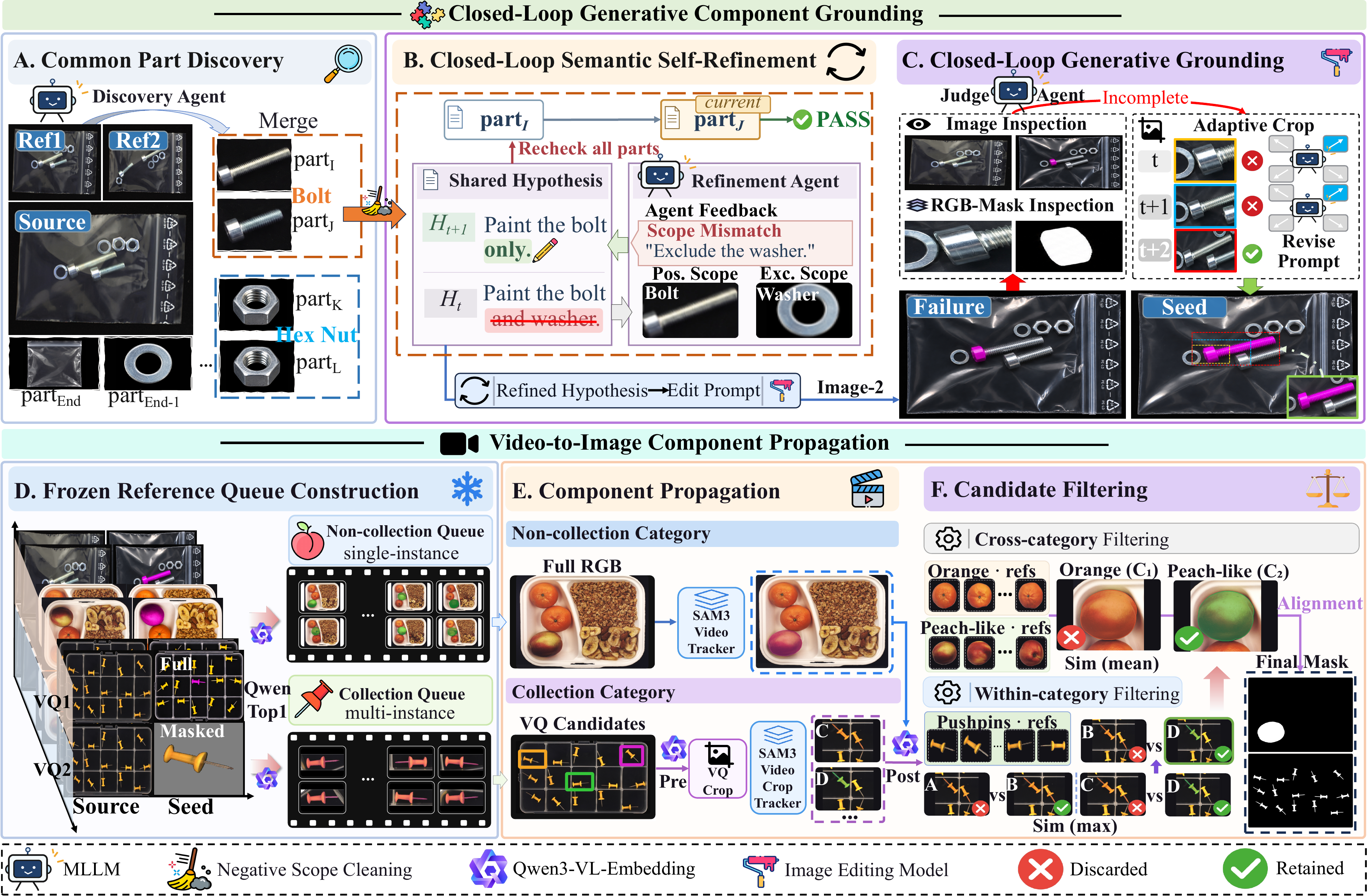}
    \caption{OWA-LAD framework for
    autonomous component construction and segmentation.
    Agents refine component definitions and generate
    segmentation seeds through closed-loop feedback.
    Frozen visual references are subsequently constructed
    for category-specific component propagation and
    candidate filtering. The two-frame seed-tracking branch
    for queue construction is omitted for clarity.}
    \label{fig:owa_framework}
\end{figure*}

OWA-LAD constructs fine-grained component masks through agentic
grounding and video-to-image propagation (Fig.~\ref{fig:owa_framework}),
then detects logical and structural anomalies through training-free
component-aware modeling (Fig.~\ref{fig:ad_framework}).

\subsection{Closed-Loop Generative Component Grounding}
\label{sec:grounding}

Figure~\ref{fig:owa_framework} organizes component grounding into Common Part Discovery (A),
Closed-Loop Semantic Self-Refinement (B), and Closed-Loop
Generative Grounding (C).
MLLM-based semantic verification and feedback-guided image
editing connect component definitions to reliable pixel masks.
The two loops have distinct roles: semantic refinement establishes
a category-wide target, whereas spatial refinement improves its
localization without redefining which regions belong to the category.

\paragraph{Common Part Discovery (A).}
Given a normal source image $I_s$ and two references
$I_{r_1},I_{r_2}$, the Discovery Agent inspects cross-image
appearance, using local views when necessary. Component granularity
is task-dependent. Modeling is
selective: it prioritizes visually distinguishable components
that recur consistently and can be reliably segmented, rather
than exhaustively naming every visible detail. Source-anchored
parts are grouped by visual identity without instance correspondence.
Each part $p_i$ receives positive and excluded scopes
$\mathcal P_i$ and $\mathcal E_i$.

Before semantic refinement, fixed-prompt Negative Scope Cleaning
compares each part's excluded scope $\mathcal E_i$ with the
positive scopes $\mathcal P_j$ of other parts in the same category.
It removes contradictory exclusions while preserving valid
negative constraints, yielding $\mathcal E_i^*$.
The cleaning operates on semantic scopes rather than pixel masks.
Let $\mathcal I_c$ denote the set of part indices
belonging to category $c$, and let
$\chi(e,\mathcal P_j)\in\{0,1\}$ indicate whether an MLLM
judges exclusion $e$ to contradict $\mathcal P_j$. The cleaned scope is:
\begin{equation}
\label{eq:negative_cleaning}
\mathcal E_i^*=\{e\in\mathcal E_i\mid
\chi(e,\mathcal P_j)=0,\ \forall j\in\mathcal I_c\setminus\{i\}\}.
\end{equation}

\paragraph{Closed-Loop Semantic Self-Refinement (B).}
The Refinement Agent maintains a category-shared hypothesis
$H_t$ defining identity, appearance, and target extent. This is
the \emph{Shared Hypothesis} in Fig.~\ref{fig:owa_framework}.
For collection categories, $H_t$ specifies painting only one
representative instance to obtain a single-instance Seed;
retrieving the remaining instances is deferred to component
propagation.
The agent checks this hypothesis against every part's fixed positive
and cleaned excluded scopes. Let
$\mathcal V_i(H_t;\mathcal P_i,\mathcal E_i^*)\in\{0,1\}$
be part $i$'s verification result and $F_i^t$ its feedback.
Positive and cleaned negative scopes remain fixed throughout
this process; feedback changes the shared hypothesis rather
than altering individual part constraints to make verification
easier. A failed check updates the shared semantics:
\begin{equation}
\label{eq:semantic_refinement}
H_{t+1}
=
\mathcal R_{\mathrm{sem}}(H_t,F_i^t).
\end{equation}
Here, $\mathcal R_{\mathrm{sem}}$ performs semantic revision.
Every revision invalidates earlier checks and restarts
verification from the first part. The \emph{Refined Hypothesis}
$H^*$ is accepted only when all $N$ parts pass under one version:
\begin{equation}
\label{eq:semantic_acceptance}
\bigwedge_{i=1}^{N}
\mathcal V_i
(H^*;\mathcal P_i,\mathcal E_i^*)
=1.
\end{equation}
Here, $N$ is the number of parts in the category.

\paragraph{Closed-Loop Generative Grounding (C).}
With $H^*$ frozen, an image editing model paints the target
in a designated color; color decoding and registration extract
a seed mask. The Judge Agent inspects full-image consistency,
mask completeness, and alignment. Failed inspection triggers
revised editing instructions and regeneration, without changing
the accepted category semantics. Full-image inspection precedes local checks to prevent
a successful crop from concealing inconsistent edits.

The agent may invoke Adaptive Crop, starting from a
mask-centered window and choosing among four diagonal
expansion directions. It inspects the original RGB content
after each expansion, adapts the local instruction, and
regenerates from the original crop rather than the failed
edited image. Let $q_t$ denote the figure's \emph{Edit Prompt},
$W_t$ the crop window at iteration $t$, and $M_t,F_t$ the
mask and review feedback. The spatial update is:
\begin{equation}
\label{eq:spatial_refinement}
(q_{t+1},W_{t+1})
=
\mathcal R_{\mathrm{spa}}
(q_t,W_t;H^*,M_t,F_t).
\end{equation}
Here, $\mathcal R_{\mathrm{spa}}$ revises the instruction and
window under fixed $H^*$. Local masks are restored to source
coordinates. Categories failing seed validation within the generation
budget or the subsequent queue-validity checks are excluded
from separate semantic modeling.

\subsection{Video-to-Image Component Propagation}
\label{sec:propagation}

Independent normal images exhibit component pose and position
variation analogous to video frames. We exploit this structure
with SAM3 tracking~\cite{carion2026sam3} and frozen visual references. The lower
half of Fig.~\ref{fig:owa_framework} organizes Frozen Reference
Queue Construction (D), Component Propagation (E), and Candidate
Filtering (F). Panel F details the within-category rules used
at Pre/Post and the subsequent cross-category arbitration.
Foreground is propagated as a special target to constrain component masks.

\paragraph{Frozen Reference Queue Construction (D).}
For each semantic component category $c$, the
verified seed mask is aligned with the source
image $I_s$, yielding $S_c=(I_s,M_c^s)$.
We apply two SAM3 Visual Queries (VQs) to ten
normal images $\{I_j\}_{j=1}^{10}$. The first, $\mathcal V_1$,
uses the complete Seed RGB; the second, $\mathcal V_2$,
masks non-target Seed regions. Both use the bounding box
of $M_c^s$ as a prompt.
In addition to the dual VQs illustrated in panel D,
independent two-frame tracking $\mathcal T_{\mathrm{seed}}$
propagates the Seed to each target image. Both routes supply the Qwen Top1 candidate pool:
\begin{equation}
\label{eq:queue_candidates}
\mathcal M_{c,j}=\mathcal V_1(I_j\mid S_c)
\cup\mathcal V_2(I_j\mid S_c)
\cup\mathcal T_{\mathrm{seed}}(I_j\mid S_c).
\end{equation}
A frozen Qwen3-VL-Embedding model~\cite{li2026qwenembedding} selects the
best-matching candidate in each image by similarity
to the Seed. Here, $\operatorname{emb}(I,M)$ denotes
the visual embedding extracted from the image region
cropped according to mask $M$,
$\operatorname{emb}(S_c)$ the Seed crop embedding,
and $\operatorname{sim}(a,b)$ the cosine similarity
between embeddings $a$ and $b$.
The selected single-instance mask of category $c$
in normal image $I_j$, denoted by
$\widehat M_{c,j}$, is obtained as follows:
\begin{equation}
\label{eq:queue_top1}
\widehat M_{c,j}
=
\underset{M\in\mathcal M_{c,j}}{\arg\max}
\operatorname{sim}
\bigl(
\operatorname{emb}(I_j,M),
\operatorname{emb}(S_c)
\bigr).
\end{equation}
A category is retained only when all ten normal images yield
valid references. The $K_{\mathrm{ref}}$ highest-similarity
image-mask pairs form the frozen reference queue $\mathcal Q_c$.
Every reference contains one selected instance; \emph{multi-instance}
in Fig.~\ref{fig:owa_framework} describes collections in target
images, not references.

\paragraph{Component Propagation (E).}
Non-collection components use $K_{\mathrm{ref}}$-reference SAM3
tracking on full RGB images.
Collections require retrieving
multiple instances: dual VQs propose candidates, Filtering Pre
removes duplicates, and candidate-centered crops undergo
$K_{\mathrm{ref}}$-reference tracking before coordinate restoration.
This reduces multi-instance segmentation to local
single-object tracking.

\paragraph{Within-Category Filtering (F).}
Filtering Pre deduplicates collection VQ candidates;
Filtering Post resolves tracking conflicts for all categories.
Both use the containment ratio of non-empty masks $M_a,M_b$:
\begin{equation}
\label{eq:mask_containment}
C(M_a,M_b)
=
\frac{|M_a\cap M_b|}
{\min(|M_a|,|M_b|)}.
\end{equation}
At containment threshold $\tau_{\mathrm{con}}$, we resolve
same-category conflicts with $C(M_a,M_b)\geq\tau_{\mathrm{con}}$
by retaining the candidate more similar to its frozen references.
For candidate mask $M$ of category $c$ in query image $I$
and reference $(I_r,M_r)\in\mathcal Q_c$, define
$\mathbf f_M=\operatorname{emb}(I,M)$ and
$\mathbf f_r=\operatorname{emb}(I_r,M_r)$.
The within-category score is:
\begin{equation}
\label{eq:within_filtering}
s_{\mathrm{within}}(M,c)
=
\max_{(I_r,M_r)\in\mathcal Q_c}
\operatorname{sim}(\mathbf f_M,\mathbf f_r).
\end{equation}
This is the figure's \emph{Sim(max)} score.

\paragraph{Cross-Category Filtering (F).}
After within-category filtering, conflicts use \emph{Sim(mean)},
the mean similarity to each candidate's frozen references:
\begin{equation}
\label{eq:cross_filtering}
s_{\mathrm{cross}}(M,c)
=
\frac{1}{K_{\mathrm{ref}}}
\sum_{(I_r,M_r)\in\mathcal Q_c}
\operatorname{sim}(\mathbf f_M,\mathbf f_r).
\end{equation}
The higher-scoring candidate retains its category.
Maximum similarity accommodates variation within a category;
mean similarity compares a conflicting candidate against the
reference set rather than one favorable match.
Foreground and residual-region modeling follow below.
Query segmentation uses frozen visual models and references,
without online MLLM calls.

\begin{figure*}[!t]
    \centering
    \includegraphics[width=\textwidth]
        {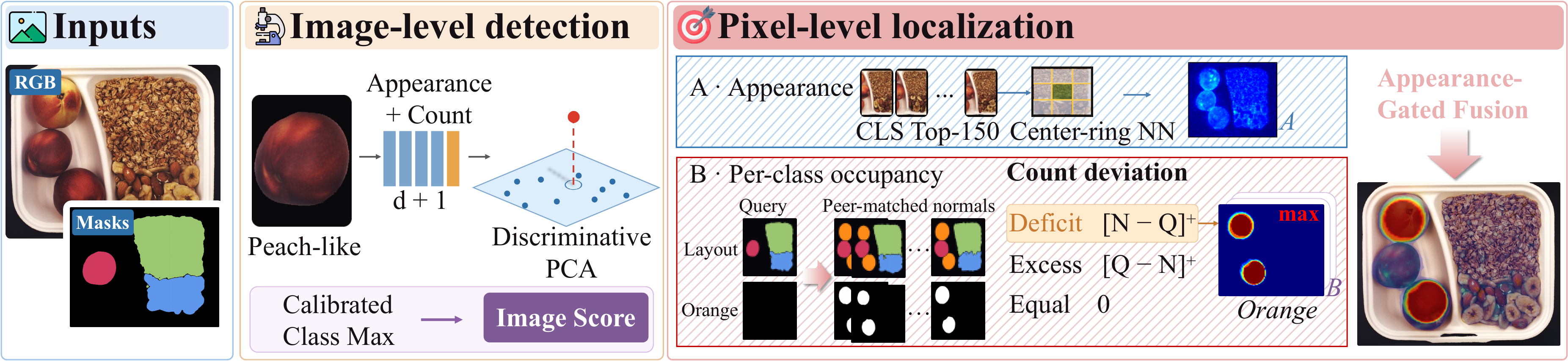}
    \caption{Component-aware anomaly modeling for representative
    semantic components. Appearance and Count form a joint
    descriptor for Discriminative PCA and calibrated class-max
    detection. Pixel localization combines appearance matching
    and per-class occupancy through Appearance-Gated Fusion.
    $N$ (Normal) and $Q$ (Query) denote the reference and query occupancy maps.
}

    \label{fig:ad_framework}
\end{figure*}

\subsection{Component-Aware Anomaly Modeling}
\label{sec:anomaly_modeling}

MLLMs struggle with precise counting~\cite{weng2025visnumbench}.
Our semantic masks provide complementary area and occupancy
measurements, combining agentic semantic reasoning with
explicit quantitative cues (Fig.~\ref{fig:ad_framework}).
The complete image-level model also includes the
whole foreground (FG) and, when eligible under the
normal-image consistency criterion, residual foreground
(FG-res). FG-res is foreground outside retained component
masks, so analysis extends beyond separately named components.
These auxiliary regions use visual-only modeling, with
special-case details deferred to the supplementary material.
For normal queries, reference retrieval and reference-statistic
estimation exclude the query image.

\paragraph{Image-Level Detection.}
For semantic category $c$, union-mask pooling of frozen
DINOv3 ViT-B features~\cite{simeoni2025dinov3} gives $\mathbf v_c\in\mathbb R^d$,
with $d=768$. The continuous quantity proxy $R_c$, rather than
an integer instance count, divides
category mask area by a unit-component area estimated from
normal training masks' areas and typical instance counts.
Robust normalization produces the joint \emph{Appearance + Count}
feature in Fig.~\ref{fig:ad_framework}:
\begin{equation}
\label{eq:component_joint_feature}
\mathbf x_c=[\mathbf v_c;z_c]\in\mathbb R^{d+1},\qquad
z_c=\frac{|R_c-\mu_c^R|}{\max(\sigma_c^R,\epsilon_R)}.
\end{equation}
Here, $\mu_c^R$ and $\sigma_c^R$ are the median and robust
scale over normal training images;
$\epsilon_R>0$ is a scale floor.
Discriminative PCA perturbs only the quantity coordinate of
normal $\mathbf x_c^+$ to generate counterfactuals
$\mathbf x_c^-$. Let $\boldsymbol\mu_c$ be the normal feature mean,
$\widetilde{\mathbf x}=\mathbf x-\boldsymbol\mu_c$, and
$\mathbf U_c$ an orthonormal subspace. The residual is
$e_c(\mathbf x)=(\|\widetilde{\mathbf x}\|^2-
\|\mathbf U_c^\top\widetilde{\mathbf x}\|^2)/(d+1)$.
The objective favors normal reconstruction and larger
counterfactual residuals:
\begin{equation}
\label{eq:discriminative_pca}
\mathcal L_c=\mathbb E[e_c(\mathbf x_c^+)]-\alpha_c
\mathbb E[e_c(\mathbf x_c^-)-e_c(\mathbf x_c^+)].
\end{equation}
Here, $\alpha_c$ controls discrimination; covariance
eigendecomposition yields the subspace without neural-network
training. Let $\mathcal S_c$ contain the category's whole-image
leave-one-out normal residuals. Calibration maps a residual
within the normal range to its empirical percentile,
$\Phi_c(e)=|\{r\in\mathcal S_c:r<e\}|/|\mathcal S_c|$.
Above $e_c^{\max}=\max\mathcal S_c$, it uses
$\Phi_c(e)=1+(e-e_c^{\max})/\hat\sigma_c$, where
$\hat\sigma_c=\max(1.4826\operatorname{MAD}(\mathcal S_c),10^{-3})$.
The figure's \emph{Calibrated Class Max} outputs
$S_{\mathrm{img}}=\max_c\Phi_c(e_c)$.

\paragraph{Appearance Branch.}
Branch $A$ retrieves the top-150 normal images
using DINOv3 CLS features. Each query patch
is matched by jointly comparing its center
feature and eight-neighbor mean feature against
the same reference patch using cosine
similarity, yielding an appearance anomaly
map $A$ from the nearest-neighbor distance. The neighborhood
term supplies local spatial context for detecting rearrangements,
complementing branch $B$'s quantity-guided occupancy response.

\paragraph{Per-Class Occupancy Branch.}
For each category $c$, branch $B$ localizes area-related deficits
and excesses using the
signed quantity deviation
$\Delta_c=R_c-\mu_c^R$ (negative for deficits
and positive for excesses). Category masks are cropped to
each image's FG bounding box and area-resized to a shared
grid. The fractional occupancies $O_{r,c}(u)$ and $O_{q,c}(u)$
at grid location $u$ are labeled $N$ (Normal) and $Q$ (Query),
respectively, in Fig.~\ref{fig:ad_framework}.
The reference set $\mathcal R_c$ contains the top-5 normal
training images ranked by mean-squared differences between
other visible components' normalized mask layouts. If no
other component supports retrieval, up to five normal references
are sampled without replacement using a fixed seed.
Directional discrepancy is defined as follows:
\begin{equation}
\label{eq:occupancy_difference}
D_{r,c}(u)=
\begin{cases}
[O_{r,c}(u)-O_{q,c}(u)]_+,
&\Delta_c<0,\\
[O_{q,c}(u)-O_{r,c}(u)]_+,
&\Delta_c>0,\\
0,&\Delta_c=0
\end{cases}.
\end{equation}
Here, $[x]_+=\max(x,0)$ denotes the positive part.
Reference certainty $w_{r,c}(u)=|2O_{r,c}(u)-1|$ downweights
partially occupied cells. Quantity severity is
$a_c=|\Delta_c|/\max(s_c,\epsilon_R)$, where
$s_c=\operatorname{IQR}(\{|R_{i,c}-\mu_c^R|\})$.
IQR is the 75th--25th percentile range over normal training images $i$.
The operator $\mathcal T$ bilinearly upsamples the grid and
places it in the query FG bounding box. Aggregation gives:
\begin{equation}
\label{eq:occupancy_aggregation}
\begin{aligned}
B_c(x)&=\mathcal T\!\left[
\frac{a_c}{|\mathcal R_c|}
\sum_{r\in\mathcal R_c}w_{r,c}D_{r,c}\right]\!(x),\\
B(x)&=\max_{c\in\mathcal C_B}B_c(x).
\end{aligned}
\end{equation}
Here, $\mathcal C_B$ indexes semantic categories with Count models;
the figure's \emph{max} denotes this category-wise aggregation.

\paragraph{Appearance-Gated Fusion.}
Appearance-Gated Fusion (AGF) suppresses
occupancy-induced false positives by adapting
branch $B$ to the appearance response:
\begin{equation}
\label{eq:appearance_gated_fusion}
\begin{aligned}
g(A)&=
\min\left(
1,\frac{\tau_A}{\max(h(A),\epsilon)}
\right),\\
M_{\mathrm{AGF}}(x)
&=
\max\left(
A(x),\lambda g(A)^2B(x)
\right).
\end{aligned}
\end{equation}
Here, $h(A)$ is the mean of the top $0.5\%$
appearance responses, $\tau_A$ the
99th-percentile threshold of $h(A)$ on
normal calibration images, $\epsilon$
a numerical stability constant, and $\lambda$
a fusion coefficient calibrated from the
95th-percentile nonzero responses of $A$
and $B$ on normal data.

\section{Experiments}
\label{sec:experiments}

\begin{table*}[!t]
\centering
\caption{Comparison on MVTec LOCO AD, MVTec AD, and VisA (\%).
Train.: visual network training on target data.
LOCO averages logical and structural results.
$\dagger$ marks our reproduced dataset blocks; others follow
LogiCo~\cite{zhang2026logico} or RAD~\cite{zhang2026rad}.
RAD uses MUAD. Bold/underline mark the best/second-best
training-free results per column, including ties.}
\label{tab:overall_comparison}
\begingroup
\footnotesize
\setlength{\tabcolsep}{2pt}
\renewcommand{\arraystretch}{1.10}
\begin{tabular*}{\textwidth}{
    @{\extracolsep{\fill}}l l c *{10}{r}@{}
}
\toprule
\multirow{2}{*}{Method}
& \multirow{2}{*}{Venue}
& \multirow{2}{*}{Train.}
& \multicolumn{2}{c}{MVTec LOCO AD}
& \multicolumn{4}{c}{MVTec AD}
& \multicolumn{4}{c}{VisA} \\
\cmidrule(lr){4-5}
\cmidrule(lr){6-9}
\cmidrule(lr){10-13}
& & & I-AUC & AU-sPRO
& I-AUC & P-AUC & P-AP & PRO
& I-AUC & P-AUC & P-AP & PRO \\
\midrule
UniNet~\cite{wei2025uninet}
& CVPR 2025
& $\checkmark$
& 83.0 & 65.5
& 99.2 & 98.6 & 64.3 & 95.4
& 97.9 & 98.7 & 45.6 & 93.0 \\

INP-Former~\cite{luo2025inpformer}
& CVPR 2025
& $\checkmark$
& 79.3 & 63.0
& 99.5 & 98.4 & 69.6 & 95.5
& 98.4 & 98.7 & 49.2 & 93.9 \\

Dinomaly~\cite{guo2025dinomaly}
& CVPR 2025
& $\checkmark$
& 83.4 & 64.8
& 99.6 & 98.8
& 71.2 & 95.5
& 98.9 & 99.3
& 57.7 & 94.8 \\

GLCF~\cite{yao2024glcf}
& TCSVT 2024
& $\checkmark$
& 78.1 & 63.7
& 93.9 & 96.4 & 49.0 & 80.5
& 87.1 & 96.1 & 28.5 & 73.2 \\

AnomalyMoE~\cite{gu2026anomalymoe}
& AAAI 2026
& $\checkmark$
& 88.2 & 63.6
& 99.5 & 98.1 & 67.0 & 94.4
& 98.1 & 99.0 & 54.6 & 94.9 \\

CSAD~\cite{hsieh2024csad}
& BMVC 2024
& $\checkmark$
& 92.9 & 70.6
& 95.8 & 97.7 & 56.3 & 86.6
& 90.6 & 97.0 & 31.1 & 73.7 \\

SALAD~\cite{fucka2025salad}
& ICCV 2025
& $\checkmark$
& 93.2 & 63.3
& 97.2 & 96.9 & 52.6 & 81.1
& 97.4 & 97.4 & 32.7 & 75.7 \\

LogiCo~\cite{zhang2026logico}
& ECCV 2026
& $\checkmark$
& 96.3 & 72.9
& 99.6 & 98.7 & 70.2 & 95.0
& 98.5 & 99.3 & 60.1 & 93.7 \\
\midrule
PatchCore~\cite{roth2022patchcore}
& CVPR 2022
& $\times$
& 75.6 & 34.4
& 99.1 & 98.4 & 65.8 & 94.4
& 94.9 & 98.5 & 48.0 & 91.0 \\

LogSAD~\cite{zhang2025logsad}
& CVPR 2025
& $\times$
& \underline{90.4} & 68.6
& 97.2 & \underline{98.5} & 69.0 & \underline{96.3}$^{\dagger}$
& \underline{97.6} & 99.0 & 46.9 & 93.0$^{\dagger}$ \\

SubspaceAD~\cite{lendering2026subspacead}
& CVPR 2026
& $\times$
& 81.2 & 69.5$^{\dagger}$
& \underline{99.1} & 98.1 & 63.9 & 95.6$^{\dagger}$
& \textbf{98.2} & \underline{99.1} & 49.6 & \textbf{96.8}$^{\dagger}$ \\

RAD~\cite{zhang2026rad}
& ICML 2026
& $\times$
& 80.6 & \underline{70.8}$^{\dagger}$
& \textbf{99.6} & 98.5 & \textbf{75.6} & 94.9
& 97.5 & 99.1 & \textbf{55.3} & 94.6 \\
\addlinespace[2pt]
\textbf{OWA-LAD}
& Ours
& $\times$
& \textbf{92.3} & \textbf{80.8}
& 97.5 & \textbf{98.7}
& \underline{73.1} & \textbf{96.7}
& 97.2 & \textbf{99.5}
& \underline{52.2} & \underline{96.2} \\
\bottomrule
\end{tabular*}
\endgroup
\end{table*}

\subsection{Experimental Setup}
\label{sec:experimental_setup}

\paragraph{Datasets and metrics.}
We evaluate on MVTec LOCO AD (5 products)~\cite{bergmann2022loco},
MVTec AD (15)~\cite{bergmann2019mvtec}, VisA (12)~\cite{zou2022visa},
and VID-AD (50 object--condition tasks)~\cite{nakata2026vidad}.
All main OWA-LAD results use automatically discovered component
vocabularies. Detection uses
image-level AUROC (I-AUC) and average precision (I-AP).
Localization uses AU-sPRO at $\mathrm{FPR}\leq0.05$ on LOCO;
MVTec AD and VisA use pixel-level AUROC (P-AUC), average
precision (P-AP), and PRO at $\mathrm{FPR}\leq0.30$.
Results are category macro-averages, with logical and structural
results averaged within each LOCO product. VID-AD uses
image-level metrics.
We select baselines with complete reported results on the
corresponding benchmarks or open-source implementations
that allow us to compute missing metrics.
For methods requiring manual priors, we provide the predefined
component vocabularies required by their implementations.

\paragraph{Implementation details.}
OWA-LAD and our reproductions follow the full-data protocol,
using train-good images for modeling and calibration.
We use frozen DINOv3 ViT-B/16~\cite{simeoni2025dinov3},
three-scale layer-11/12 pixel descriptors (1536 dimensions),
and layer-12 image features at 512/1024 resolutions.
DeepSeek-V4.1-Flash~\cite{deepseek2026flash} guides discovery
and feedback, and GPT Image-2~\cite{openai2026gptimage2} edits images to construct seeds,
with at most five attempts per target. Ten images are used
only for queue construction ($K_{\mathrm{ref}}=7$,
$\tau_{\mathrm{con}}=0.85$).
Appearance and occupancy retrieve up to
150 and five normal references, respectively. The supplementary material provides further implementation
details, evaluation protocols, and analyses.

\subsection{Comparison with Existing Methods}
\label{sec:main_results}

\begin{figure}[!t]
\centering
\includegraphics[width=\columnwidth]{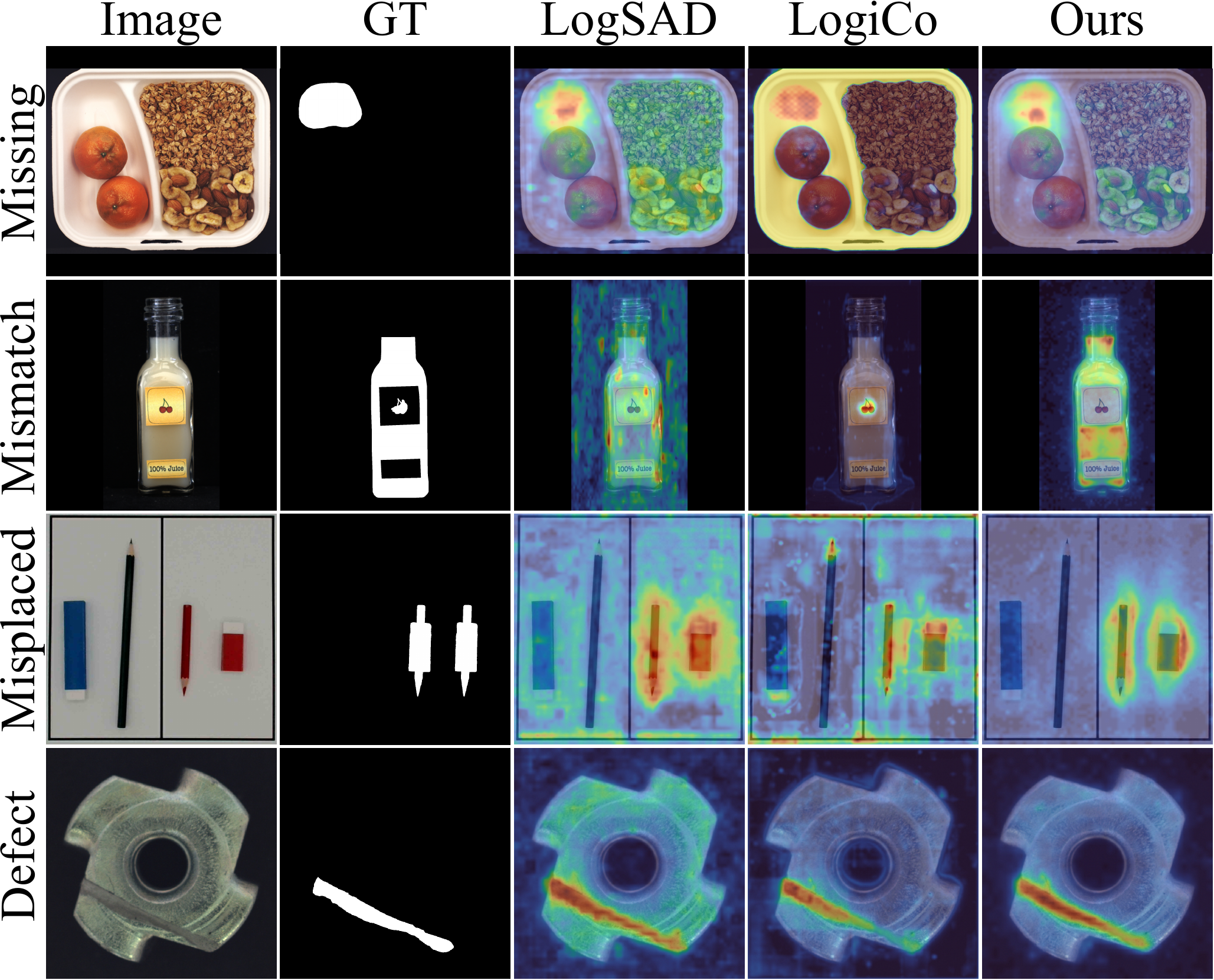}
\caption{Anomaly localization on missing components, semantic mismatch,
misplacement, and structural defects (top to bottom).
VID-AD GT is manually supplemented with SAM3 as the union
of current and ideal object regions, for illustration only.}
\label{fig:anomaly_localization}
\end{figure}

\begin{figure*}[!t]
\centering
\includegraphics[width=\textwidth]{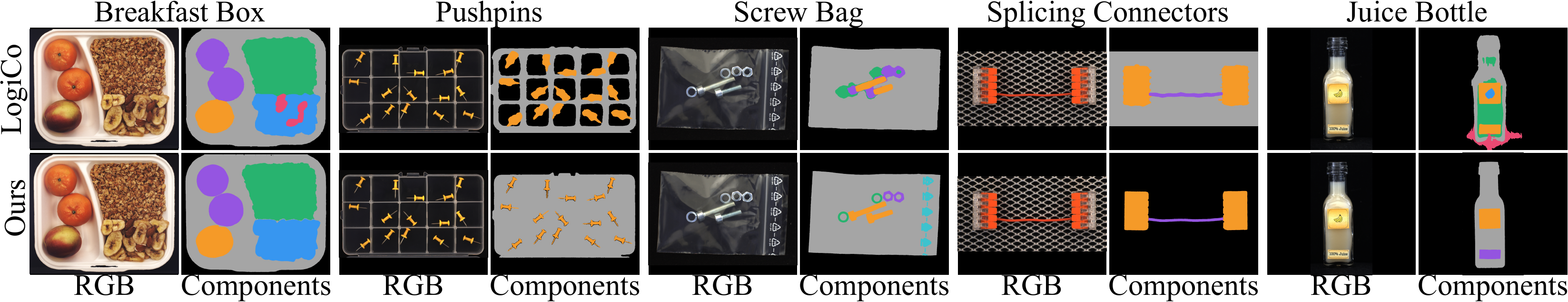}
\caption{Component maps for the same normal images: LogiCo (top)
uses predefined prompts; OWA-LAD (bottom) discovers semantic
components automatically. Colors distinguish component categories.}
\label{fig:component_segmentation}
\end{figure*}

\paragraph{Unified anomaly detection.}
OWA-LAD ranks first or second among training-free methods on
eight of ten metrics (Table~\ref{tab:overall_comparison}). On LOCO,
it achieves 92.27\% I-AUC and 80.80\% AU-sPRO, exceeding
the strongest training-based localization baseline, LogiCo,
by 7.90 percentage points (pp). Its leading training-free
MVTec AD P-AUC/PRO and VisA P-AUC further demonstrate
strong structural localization. Figures~\ref{fig:anomaly_localization}
and~\ref{fig:component_segmentation} show anomaly and component maps.

\begin{table}[t]
\centering
\caption{Image-level AUROC on VID-AD (\%). White/Cable/Mesh
denote backgrounds; Low/Blur denote low-light and blurry
capture conditions. Scores are averaged over ten scenarios
per condition; Mean averages all five conditions. VID-AD denotes the dataset's
language-based method. $\dagger$: our reproduction;
other baselines follow the VID-AD paper~\cite{nakata2026vidad}.
Bold marks the best result in each column.}
\label{tab:vid_ad}
\begingroup
\footnotesize
\setlength{\tabcolsep}{1.2pt}
\renewcommand{\arraystretch}{1.08}
\begin{tabular*}{\columnwidth}{@{\extracolsep{\fill}}llrrrrrr@{}}
\toprule
Method & Venue & White & Cable & Mesh & Low
& Blur & Mean\\
\midrule
EfficientAD~\cite{batzner2024efficientad} & WACV 2024 & 52.6 & 60.2 & 60.8 & 47.9 & 48.0 & $53.9$\\
PatchCore~\cite{roth2022patchcore} & CVPR 2022 & 40.4 & 45.0 & 48.0 & 46.9 & 42.0 & $44.5$\\
PaDiM~\cite{defard2021padim} & ICPR W. 2021 & 34.8 & 35.4 & 42.8 & 35.4 & 40.3 & $37.8$\\
VAE~\cite{kingma2014vae} & ICLR 2014 & 44.8 & 49.4 & 45.4 & 47.2 & 39.3 & $45.2$\\
AnoGAN~\cite{schlegl2017anogan} & IPMI 2017 & 48.9 & 54.8 & 49.2 & 47.4 & 46.8 & $49.4$\\
CSAD~\cite{hsieh2024csad} & BMVC 2024 & 69.3 & 62.4 & 64.1 & 69.4 & 65.7 & $66.2$\\
UniVAD~\cite{gu2025univad} & CVPR 2025 & 57.4 & 59.2 & 57.0 & 57.3 & 55.9 & $57.4$\\
VID-AD~\cite{nakata2026vidad} & arXiv 2026 & 82.5 & 81.1 & 84.8 & 84.2 & 82.6 & $83.1$\\
LogSAD~\cite{zhang2025logsad}$^{\dagger}$ & CVPR 2025 & 71.4 & 71.3 & 71.9 & 76.8 & 69.4 & $72.2$\\
LogiCo~\cite{zhang2026logico}$^{\dagger}$ & ECCV 2026 & 80.4 & 82.4 & 81.9 & 86.5 & 77.3 & $81.7$\\
\textbf{OWA-LAD} & Ours & \textbf{91.1} & \textbf{91.8}
& \textbf{93.5} & \textbf{90.2} & \textbf{85.9}
& $\mathbf{90.5}$\\
\bottomrule
\end{tabular*}
\endgroup
\end{table}

\paragraph{Generalization on VID-AD.}
OWA-LAD leads all five conditions with 90.52\% mean I-AUC,
7.42 pp above the language-based baseline (Table~\ref{tab:vid_ad}).
Across backgrounds, low light, and blur, it adapts without
manual component vocabularies or product logic.

\begin{table}[!t]
\centering
\caption{Ablation of component-aware detection and localization
(\%). A/B denote appearance/occupancy; AGF is appearance-gated
fusion. Bold marks only the best Mean in each panel.}
\label{tab:modeling_ablation}
\begingroup
\footnotesize
\setlength{\tabcolsep}{3pt}
\renewcommand{\arraystretch}{1.08}
\textbf{(a) LOCO image-level detection: I-AUC}\\[2pt]
\begin{tabular*}{\columnwidth}{@{\extracolsep{\fill}}lrrr@{}}
\toprule
Setting & Logical & Structural & Mean\\
\midrule
Visual PCA & 88.4617 & 92.2483 & 90.3550\\
Visual + Count PCA & 90.6715 & 91.6572 & 91.1644\\
Discriminative PCA & 93.5142 & 91.0279 & \textbf{92.2710}\\
\bottomrule
\end{tabular*}\\[5pt]
\textbf{(b) Pixel-level localization}\\[2pt]
\begin{tabular*}{\columnwidth}{@{\extracolsep{\fill}}lrrrr@{}}
\toprule
Setting & \shortstack{LOCO\\AU-sPRO} & \shortstack{MVTec AD\\PRO}
& \shortstack{VisA\\PRO} & Mean\\
\midrule
A only & 73.7112 & 96.8929 & 96.4363 & 89.0135\\
A + B & 80.3705 & 95.3681 & 95.9784 & 90.5723\\
A + B + AGF & 80.7951 & 96.7428 & 96.2244 & \textbf{91.2541}\\
\bottomrule
\end{tabular*}
\endgroup
\medskip
\caption{Mask sources for OWA-LAD on LOCO (\%).
LogiCo FG is its non-background union.
Normal statistics are rebuilt for each source.}
\label{tab:mask_source}
\begingroup
\footnotesize
\setlength{\tabcolsep}{1.5pt}
\begin{tabular*}{\columnwidth}{@{\extracolsep{\fill}}lrrrrrr@{}}
\toprule
\multirow{2}{*}{Mask source} & \multicolumn{3}{c}{I-AUC $\uparrow$}
& \multicolumn{3}{c}{AU-sPRO $\uparrow$}\\
\cmidrule(lr){2-4}\cmidrule(lr){5-7}
& Log. & Str. & Mean & Log. & Str. & Mean\\
\midrule
LogiCo & 91.11 & \textbf{93.14} & 92.13 & 75.22 & \textbf{86.02} & 80.62\\
OWA-LAD & \textbf{93.51} & 91.03 & \textbf{92.27} & \textbf{76.60} & 84.99 & \textbf{80.80}\\
\bottomrule
\end{tabular*}
\endgroup
\end{table}

\subsection{Ablation Studies}
\label{sec:ablations}

\paragraph{Component-aware anomaly modeling.}
Adding Count to visual PCA improves logical I-AUC by 2.21 pp;
discriminative PCA adds 2.84 pp and yields the best mean I-AUC
across logical and structural anomalies (Table~\ref{tab:modeling_ablation}a).
Occupancy (A+B) improves LOCO AU-sPRO by 6.66 pp over A but
lowers MVTec AD and VisA PRO (Table~\ref{tab:modeling_ablation}b). AGF recovers much of this structural-localization loss and
further improves LOCO AU-sPRO, yielding the best mean score.
Using the same downstream OWA-LAD model, our automatically
constructed masks are competitive with those from a manually
guided, training-based method (Table~\ref{tab:mask_source}).

\begin{figure}[!b]
\centering
\includegraphics[width=\columnwidth,trim=0 14 0 10,clip]{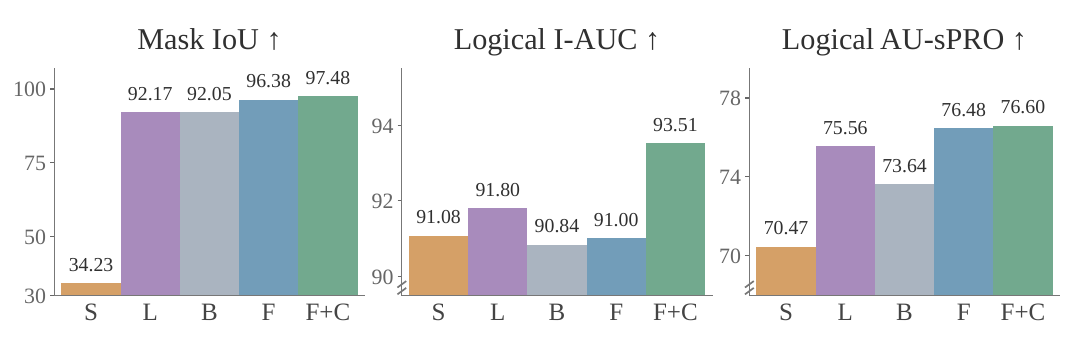}
\caption{Component construction and agent comparison (\%).
S: SAM3 Blind Retry; B: generative Blind Retry;
F: feedback; F+C: feedback with Adaptive Crop.
L replaces DeepSeek-V4.1-Flash with GPT-6-Luna~\cite{openai2026gpt6luna} for full-loop review
and feedback. Each target is given at most five attempts.
Mask IoU uses the manual GT in Table~\ref{tab:filtering_ablation}
and averages over the fixed discovered categories, with missing
outputs treated as empty masks;
I-AUC and AU-sPRO evaluate logical anomalies.}
\label{fig:seed_refinement}
\end{figure}

\paragraph{Agentic seed refinement.}
Feedback and Adaptive Crop improve final mask accuracy and
downstream logical localization (Fig.~\ref{fig:seed_refinement}).
The complete loop achieves 97.48\% Mask IoU and improves
logical AU-sPRO over SAM3 seeds by 6.13 pp. FG and FG-res
preserve coarse foreground coverage when semantic masks are
incomplete, helping explain the smaller I-AUC gains and the
substantial baseline performance with SAM3 seeds. Even with
the weaker GPT-6-Luna reviewer, the full loop retains
92.17\% Mask IoU and 75.56\% logical AU-sPRO.

\paragraph{Candidate filtering.}
Cross-category conflict resolution provides the largest filtering
gain. Combined with within-category filtering, it achieves
97.48\% mask IoU against GT and improves LOCO
AU-sPRO by 4.46 pp (Table~\ref{tab:filtering_ablation}).

\begin{table}[!t]
\centering
\caption{Candidate filtering on LOCO (\%). Within: Pre/Post;
Cross: category conflicts. Mask IoU uses manual component GT
from ten images per image category, for evaluation only.}
\label{tab:filtering_ablation}
\begingroup
\scriptsize
\setlength{\tabcolsep}{2pt}
\renewcommand{\arraystretch}{1.10}
\begin{tabular*}{\columnwidth}{@{\extracolsep{\fill}}ccrrr@{}}
\toprule
Within & Cross & Mask IoU $\uparrow$ & I-AUC $\uparrow$ & AU-sPRO $\uparrow$\\
\midrule
$\times$ & $\times$ & 89.54 & 90.27 & 76.34\\
$\checkmark$ & $\times$ & 90.52 & 90.52 & 77.45\\
$\times$ & $\checkmark$ & 96.98 & 91.66 & 79.82\\
$\checkmark$ & $\checkmark$ & \textbf{97.48} & \textbf{92.27} & \textbf{80.80}\\
\bottomrule
\end{tabular*}
\endgroup
\medskip
\caption{Feature and same-feature appearance ablations
on LOCO (\%). F0: single-scale 512, layer 12;
F1: no 1024 image branch; F2: highest pixel scale only;
F3: three pixel scales, layer 12 only; F4: full model.
App.: same-feature full-bank patch matching.
Bold highlights the full model.}
\label{tab:feature_ablation_full}
\begingroup
\footnotesize
\setlength{\tabcolsep}{2pt}
\renewcommand{\arraystretch}{1.05}
\begin{tabular*}{\columnwidth}{@{\extracolsep{\fill}}lrrr@{}}
\toprule
Setting & I-AUC $\uparrow$ & I-AP $\uparrow$ & AU-sPRO $\uparrow$\\
\midrule
F0 & 90.30 & 89.32 & 72.48\\
F1 & 91.18 & 89.74 & 80.80\\
F2 & 92.27 & 90.42 & 78.81\\
F3 & 92.27 & 90.42 & 76.65\\
\textbf{F4 (Full)} & \textbf{92.27} & \textbf{90.42} & \textbf{80.80}\\
App. & 83.31 & 83.64 & 73.51\\
\bottomrule
\end{tabular*}
\endgroup
\end{table}

\paragraph{Feature configuration.}
Removing the 1024 image branch reduces I-AUC by 1.09 pp;
using layer 12 alone for pixel descriptors reduces AU-sPRO by
4.14 pp (Table~\ref{tab:feature_ablation_full}), supporting
multi-resolution and cross-layer features.
With identical pixel descriptors and normal training images,
OWA-LAD exceeds full-bank patch matching by 8.96 pp I-AUC
and 7.28 pp AU-sPRO on LOCO (Table~\ref{tab:feature_ablation_full}).

\section{Conclusion}
\label{sec:conclusion}

We presented OWA-LAD, an agentic framework that adapts
component-aware anomaly detection to new products using
only normal images. Closed-loop semantic verification
and generative grounding construct reliable component
seeds, while cross-image propagation builds reusable
references. These representations support training-free
detection and localization through appearance, quantity,
and spatial occupancy, without manually specified component
vocabularies or test-time generative reasoning. Experiments
on four benchmarks demonstrate strong logical-anomaly
localization and generalization across products and capture
conditions. Current limitations include offline construction
costs and, for products with multiple normal configurations,
reliance on subtype-specific references, statistics, and reliable
subtype matching. Improving construction efficiency and
robustness across subtypes remains future work.

\section*{LLM Usage Statement}

We used DeepSeek-V4.1-Flash for component discovery, semantic scope refinement, and seed review with feedback, and OpenAI GPT Image-2 for target-region painting and component seed construction. In the agent comparison shown in Figure~6, GPT-6-Luna was used in place of DeepSeek-V4.1-Flash as an alternative model for full-loop review and feedback. ChatGPT was used to assist with manuscript drafting, translation, language polishing, grammatical correction, and code preparation. All AI-assisted content and code were reviewed and refined by the authors, who take full responsibility for the final manuscript, methodology, implementation, and experimental results.

{
    \small
    \bibliographystyle{ieeenat_fullname}
    \bibliography{main}
}

\end{document}